%% file: iclr2027_conference.tex
\documentclass{article}
\usepackage{iclr2027_conference,times}
\usepackage{comment}
\usepackage{graphicx}
\usepackage{booktabs}   
\usepackage{multirow}   
\usepackage{capt-of}    
\usepackage{amssymb}    
\usepackage[table]{xcolor}
\colorlet{blue}{black}
\usepackage{svg}
\usepackage[most]{tcolorbox}
\input{math_commands.tex}

\usepackage{pifont}
\usepackage{hyperref}
\usepackage{url}

\newtcolorbox{promptbox}[1]{
    breakable,
    colback=gray!3,
    colframe=gray!45,
    boxrule=0.5pt,
    arc=1.5pt,
    left=6pt,
    right=6pt,
    top=5pt,
    bottom=5pt,
    title={#1},
    fonttitle=\bfseries
}

\title{Driving-OPD: Learning Complementary Driving Experts with Reward Variance-Aware RL and On-Policy Distillation}

\author{%
\textbf{Zhiqi Xia}$^{1,3,*}$ \quad
\textbf{Yihuan Wang}$^{2,3,*}$ \quad
\textbf{Jinlong Hu}$^{1}$ \quad
\textbf{Yikang Zhou}$^{1}$ \quad
\textbf{Congliang Li}$^{3}$ \\
\textbf{Junjie Yao}$^{3}$ \quad
\textbf{Chao Lu}$^{3}$ \quad
\textbf{Huanran Wang}$^{3}$ \quad
\textbf{Zhiyong Cui}$^{2}$ \quad
\textbf{Shunping Ji}$^{1,\text{\ding{41}}}$ \\[5pt]
$^{1}$Wuhan University \qquad
$^{2}$Beihang University \qquad
$^{3}$Hello TransTech \\[3pt]
\texttt{xiazhiqi@whu.edu.cn} \quad
\texttt{jishunping@whu.edu.cn}
}

\iclrfinalcopy 
\begin{document}

\maketitle
\begingroup
\renewcommand{\thefootnote}{}
\footnotetext{%
$^{*}$This work was conducted during the authors' internships
at Hello TransTech. \quad
\ding{41} Corresponding author.
}
\endgroup

\begin{abstract}
Reinforcement learning (RL) is increasingly adopted for post-training of Vision-Language-Action (VLA) models in end-to-end autonomous driving. However, existing approaches mainly optimize a single policy, leaving the effect of different RL treatments on driving capabilities underexplored. Under structured driving rewards, we find that GRPO's variance-dependent scaling changes the relative optimization emphasis across rollout groups. Motivated by this, we introduce reward-variance-aware RL, which explores different treatments of variance-dependent scaling to induce complementary driving specializations. Specifically, Dr.GRPO removes standard-deviation normalization and yields a safety-oriented expert, while our Variance-Gated Scaling GRPO (VGS-GRPO) retains controlled variance-dependent scaling and produces a progress-oriented expert from the same base policy and RL data. Building on this finding, we propose Driving-OPD, a three-stage post training framework consisting of supervised fine-tuning (SFT), reward-variance-aware RL for complementary expert learning, and On-Policy Distillation (OPD) for expert integration. We use Win-Margin-Based Scenario Selection and Dual-Teacher Routing to improve multi-expert distillation by providing more effective expert-specific supervision. Without explicit Chain-of-Thought reasoning or additional planning modules, Driving-OPD directly generates trajectories autoregressively and achieves \textbf{92.8} PDMS on NAVSIM v1 and \textbf{91.4} EPDMS on NAVSIM v2, highlighting the strong post-training potential of autoregressive Driving VLAs.

\end{abstract}

\section{Introduction}
Recent advances in Vision-Language-Action (VLA) models have increasingly
extended end-to-end autonomous driving toward unified perception, reasoning,
and action generation
~\citep{fu2025orion, drivevlaw0, recogdrive, liu2025occvla,
zhou2026opendrivevla}.
Alongside these advances, reinforcement learning (RL) has emerged as an
effective post-training strategy for directly optimizing driving-specific
objectives beyond imitation learning
~\citep{jiang2025alphadrive, recogdrive, luo2025adathinkdrive,
yuan2026autodrive, xu2025wam}.

However, existing RL-based post-training approaches often rely on either
large-scale optimization over extensive training data
~\citep{recogdrive, wamflow},
or carefully curated scenario subsets, sometimes through iterative
rollout-based filtering and resampling
~\citep{curiousvla}.
More fundamentally, they typically optimize a single policy under a fixed RL
recipe, implicitly assuming that different driving capabilities can improve
along the same optimization direction. Yet driving objectives involve heterogeneous signals~\citep{navsimv1, navsimv2}, ranging from safety-critical failures to fine-grained differences in driving quality, which may respond differently to the same optimization treatment. This raises a broader question: \emph{can different RL treatments uncover complementary driving capabilities rather than forcing them into a single optimization direction?} We study this question in autoregressive Driving VLAs under a simple
post-training setting using a small training subset selected through
score-based sampling.

To understand how RL emphasizes different driving signals, we examine the contribution of rollout groups in GRPO~\citep{grpo} and identify reward variance as a key factor in their relative optimization emphasis. Under NAVSIM~\citep{navsimv1}'s PDMS, high-variance groups often contain both successful and safety-critical failed trajectories, whereas low-variance groups mainly reflect finer differences in driving quality. Since GRPO normalizes rewards by the group-wise standard deviation, these groups receive markedly different scaling. We therefore explore \emph{reward-variance-aware RL} through two treatments: Dr.GRPO~\citep{drgrpo}, which removes standard-deviation normalization, and our Variance-Gated Scaling GRPO (VGS-GRPO), which retains controlled variance-dependent scaling. The two treatments induce complementary specializations from the same base policy and RL data: Dr.GRPO yields a safety-oriented expert, while VGS-GRPO produces a progress-oriented expert.


\begin{figure}[t!]
    \centering
    \includegraphics[width=\linewidth]{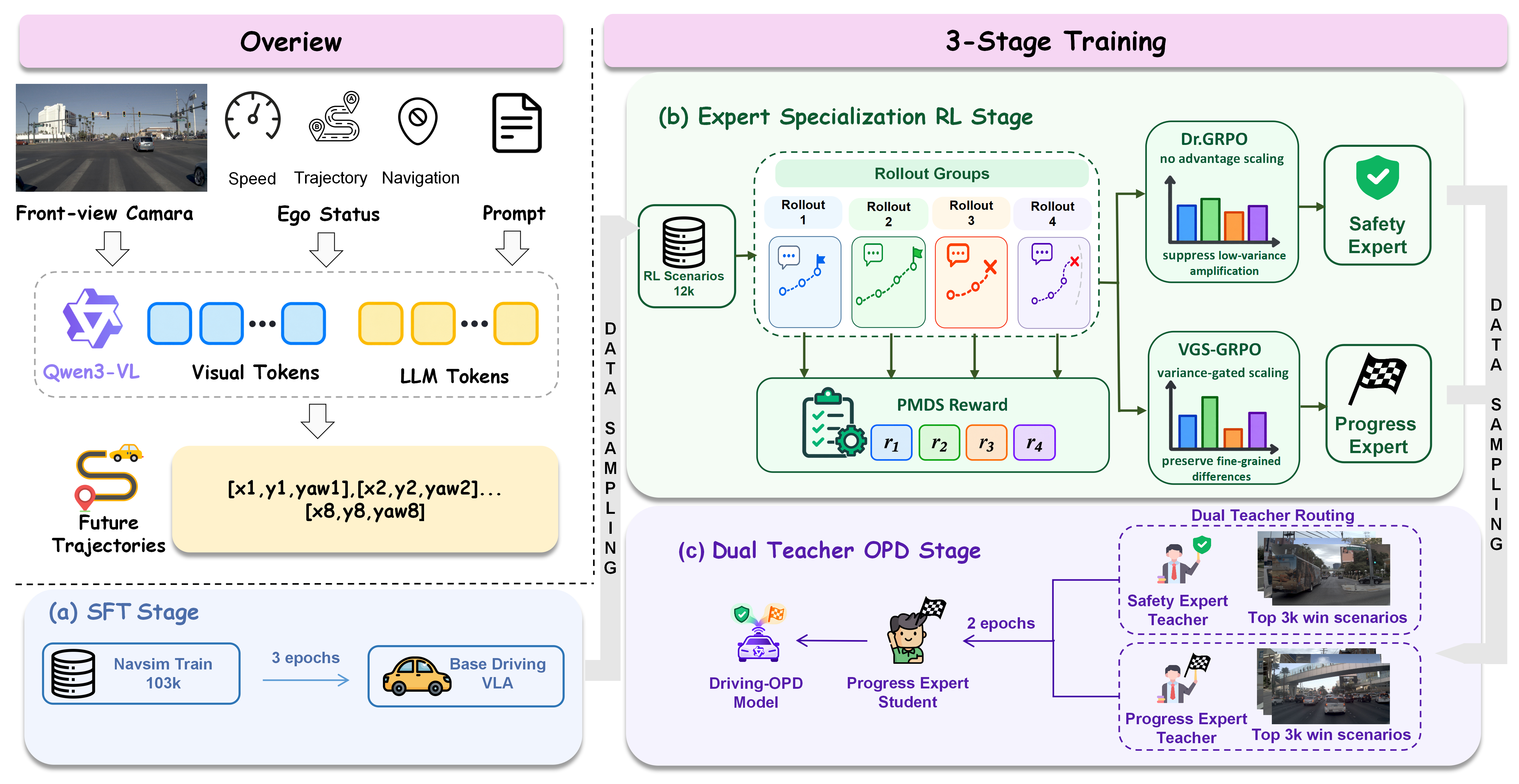}
   \caption{\textbf{Overview of Driving-OPD.}
Driving-OPD directly generates future trajectories in the autoregressive
output space of Qwen3-VL. Our three-stage post-training pipeline consists of
(a) SFT for the base policy, (b) Dr.GRPO and VGS-GRPO for learning
complementary safety and progress experts, and (c) Dual-Teacher OPD for
integrating the two experts into a single policy.}
    \label{fig:framework}
    \vspace{-0.2cm}
\end{figure}

The complementary specializations of the two experts motivate us to integrate
their strengths within a single policy. To this end, we propose Driving-OPD, a
three-stage \emph{specialize-then-integrate} framework consisting of supervised
fine-tuning (SFT), reward-variance-aware RL for complementary expert learning,
and On-Policy Distillation~\citep{opd1, opd2} (OPD) for expert integration, as illustrated in
Fig.~\ref{fig:framework}. In OPD, the student generates on-policy output tokens,
while the expert teacher provides next-token distributions conditioned on the
student-generated prefixes, aligning training with the contexts encountered at
inference and mitigating the prefix mismatch of off-policy distillation
~\citep{ross2011reduction}. To integrate multiple experts, we further introduce
Win-Margin-Based Scenario Selection to identify scenarios with clear
expert-specific advantages and Dual-Teacher Routing to assign the corresponding
safety- or progress-oriented teacher. Together, these designs consolidate
complementary driving capabilities into a single autoregressive policy.
Without explicit Chain-of-Thought reasoning or additional planning modules,
Driving-OPD achieves 92.8 PDMS on NAVSIM v1~\citep{navsimv1} and 91.4 EPDMS
on NAVSIM v2~\citep{navsimv2}. Our main contributions are summarized as follows:
\begin{itemize}
\item We reveal how reward-variance treatment shapes GRPO optimization under structured driving rewards, and develop reward-variance-aware RL to obtain complementary driving experts.

\item We propose Driving-OPD, a three-stage \emph{specialize-then-integrate} framework that uses SFT to establish the base policy, reward-variance-aware RL to obtain complementary experts, and OPD to integrate their strengths into a single policy.

\item To our knowledge, we are the first to apply OPD to multi-expert integration in Driving VLAs. We further introduce Win-Margin-Based Scenario Selection and Dual-Teacher Routing, enabling Driving-OPD to achieve state-of-the-art performance on NAVSIM.

\end{itemize}

\section{RELATED WORK}
\paragraph{Trajectory Generation in Driving VLAs.}
Recent Driving VLAs mainly follow two trajectory-generation paradigms.
One line of work employs dedicated diffusion- or flow-matching-based planners~\citep{recogdrive, zhou2026spanvla, li2026unidrivevla},
which take hidden representations from the VLM as conditioning features and
decode them into continuous future trajectories.
Another directly represents and generates future trajectories within the
VLM's autoregressive output space~\citep{onevl, autovla, zhou2026opendrivevla}.
This allows driving rewards to directly optimize the trajectory-generating
VLM policy. Our work investigates how different RL treatments shape such
autoregressive driving policies.

\paragraph{RL in Driving VLAs.}
Existing RL post-training methods for Driving VLAs mainly follow three directions.
Some perform RL over large or even full training sets~\citep{recogdrive, wamflow}, while others reduce the RL data through carefully designed, often iterative rollout-based scenario selection~\citep{curiousvla}.
At the algorithmic level, NoRD~\citep{nord} identifies difficulty bias in
standard GRPO~\citep{grpo} and mitigates it with Dr.GRPO~\citep{drgrpo} by
removing reward standard-deviation normalization. While NoRD focuses on
recovering suppressed learning signals under a single policy, we further study reward variance as an optimization factor itself. We find that different
variance treatments induce distinct and complementary driving capabilities,
motivating their specialization and subsequent integration.

\paragraph{On-Policy Distillation.}
On-Policy Distillation (OPD) has been increasingly explored in Large Language
Models (LLMs) for efficient capability transfer and integration~\citep{deepseekv4, mimo, qwen3}. Existing
methods mainly fall into two categories: one distills a stronger teacher into a
smaller student~\citep{opd1, aclopd}, while the other consolidates multiple
specialized experts into a single model~\citep{mopd, deepseekv4}. In OPD, the student generates on-policy rollouts, while the teacher provides next-token distributions on the resulting student-generated prefixes. Compared with RL methods that rely on multiple rollouts and sparse reward signals, OPD can provide dense token-level supervision from a single student rollout, making capability transfer more data- and compute-efficient. In autonomous driving, existing OPD methods mainly focus on asymmetric
single-teacher distillation, either from a larger LLM teacher to a smaller
LLM student~\citep{opdav1} or from a privileged RL teacher to a
non-privileged student~\citep{opdav2}. In contrast, we use OPD to integrate multiple complementary experts derived 
from the same base Driving VLA.


\section{Rethinking Reward Variance in Driving GRPO}
\label{sec:variance_analysis}

\subsection{Reward Variance-Induced Optimization Imbalance}

We first examine how reward variance affects the group-relative advantage in
GRPO. For the $i$-th sample in a rollout group $\mathcal{G}$, the advantage is
computed as
\begin{equation}
A_i^{\mathrm{GRPO}}
=
\frac{r_i-\mu_{\mathcal{G}}}
{\sigma_{\mathcal{G}}+\epsilon},
\label{eq:grpo_advantage}
\end{equation}
where $\mu_{\mathcal{G}}$ and $\sigma_{\mathcal{G}}$ denote the mean and
standard deviation of the group rewards, respectively. The division by
$\sigma_{\mathcal{G}}$ assigns much stronger scaling to low-variance groups
than to high-variance groups.

\begin{figure}[t!]
    \centering
    \includegraphics[width=\linewidth]{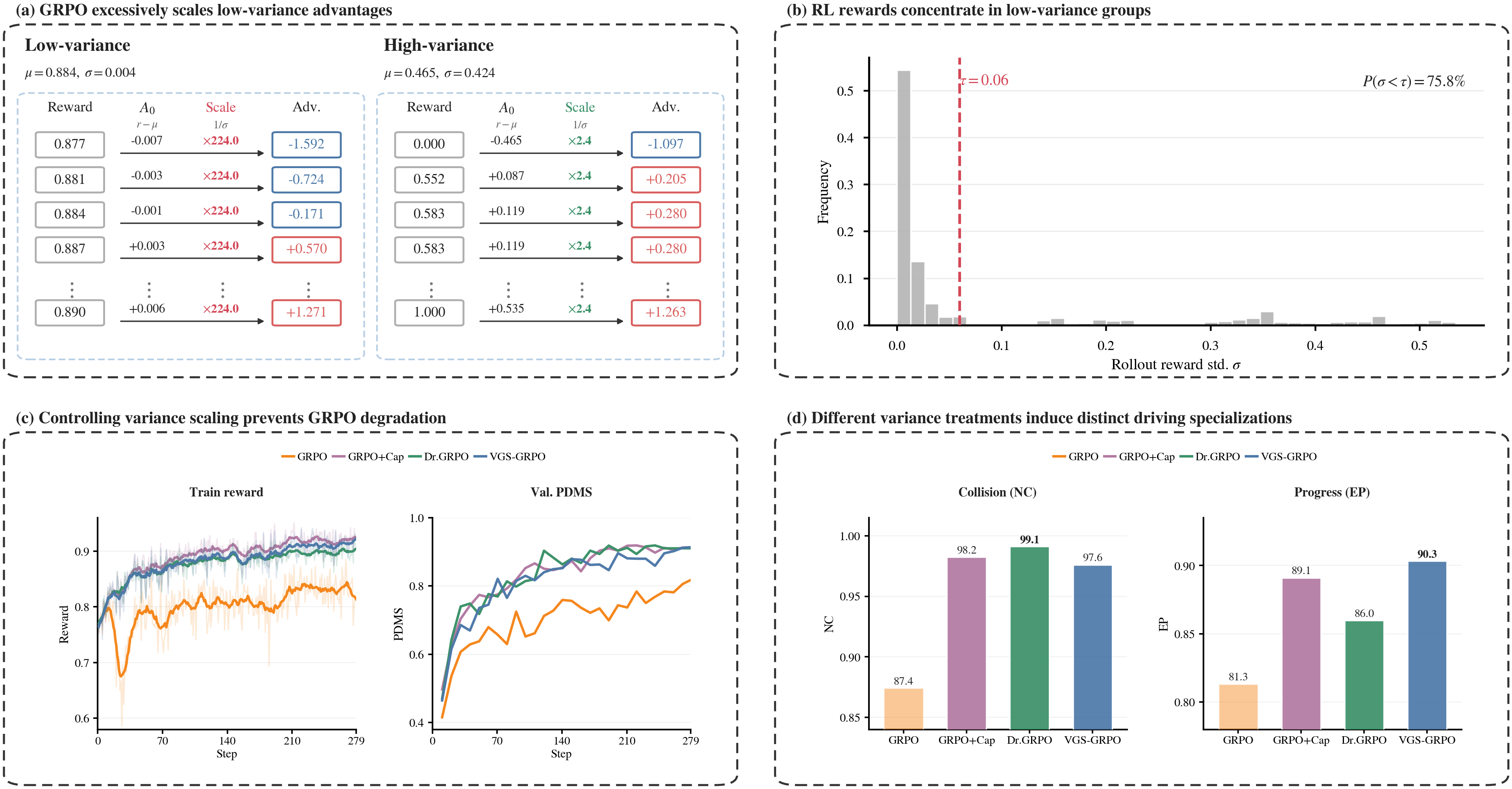}
    \caption{\textbf{Reward variance shapes optimization and driving specialization in GRPO.}
    (a) Standard GRPO applies substantially stronger advantage scaling to
    low-variance groups than to high-variance groups.
    (b) Most rollout groups during RL fall into the low-variance regime.
    (c) Controlling variance-dependent scaling prevents the training degradation
    of standard GRPO.
    (d) Different variance treatments induce distinct driving specializations,
    with Dr.GRPO favoring safety and VGS-GRPO achieving stronger ego progress.}
    \label{fig:reward_variance}
    \vspace{-0.3cm}
\end{figure}

Figure~\ref{fig:reward_variance}(a) shows two real rollout groups collected
during our RL training. In the low-variance group
($\sigma_{\mathcal{G}}\approx0.004$), GRPO applies a scaling factor of about
$\times224$, whereas the high-variance group
($\sigma_{\mathcal{G}}\approx0.424$) is scaled by only about $\times2.4$.
Consequently, very small reward differences in low-variance groups can produce
advantage magnitudes comparable to those induced by much larger reward
differences in high-variance groups.

This effect is particularly relevant under the structured PDMS reward used in
NAVSIM:
\begin{equation}
\mathrm{PDMS}
=
NC \cdot DAC \cdot
\frac{5EP + 5TTC + 2C}{12},
\label{eq:pdms}
\end{equation}
where $NC$ and $DAC$ denote no-at-fault collision and drivable-area compliance,
while $EP$, $TTC$, and $C$ denote ego progress, time-to-collision, and comfort,
respectively. In our rollouts, high-variance groups often contain both
successful and safety-critical failed trajectories, whereas low-variance groups
mainly reflect finer reward differences among otherwise successful trajectories (see \autoref{app:variance_emphasis} for detailed statistics).
This creates a variance-dependent imbalance in advantage weighting: small reward
differences in low-variance groups receive stronger amplification, whereas
reward differences in high-variance groups receive weaker scaling despite
being more frequently associated with safety-critical failures. Since
low-variance groups also constitute a large fraction of the collected rollouts
(Fig.~\ref{fig:reward_variance}(b)), this imbalance is prevalent during RL training.

Under this setting, standard GRPO exhibits clear performance degradation during
RL training (Fig.~\ref{fig:reward_variance}(c)). To examine whether this
degradation is driven by excessive variance-dependent scaling, we simply limit
the maximum scaling factor to $s_{\max}=8$. This single change is sufficient to
prevent the degradation, indicating that excessive scaling is a key contributor
to the observed optimization imbalance.

\subsection{Reward Variance Shapes Driving Specialization}

Preventing training degradation does not necessarily lead to the same driving
behavior. NoRD~\citep{nord} adopts Dr.GRPO, which removes group-wise standard-deviation
scaling:
\begin{equation}
A_i^{\mathrm{Dr.GRPO}}
=
r_i-\mu_{\mathcal{G}}.
\label{eq:drgrpo_advantage}
\end{equation}

Consistent with NoRD, we find that Dr.GRPO maintains stable RL
training (Fig.~\ref{fig:reward_variance}(c)). Beyond this, Dr.GRPO exhibits a
clear safety-oriented specialization, with strong collision avoidance and
drivable-area compliance but more conservative improvement in ego progress
(Fig.~\ref{fig:reward_variance}(d)). This suggests that reward-variance treatment shapes driving specialization: 
removing variance-dependent scaling preserves the influence of large reward 
differences often associated with safety-critical failures, whereas retaining 
variance sensitivity maintains greater sensitivity to finer reward differences.

\section{Methodology}

Building on the above analysis, we propose \textbf{Variance-Gated Scaling GRPO
(VGS-GRPO)}, which retains controlled variance-dependent scaling.
Together with Dr.GRPO, the two treatments form our \emph{reward-variance-aware RL}
strategy and yield complementary progress- and safety-oriented experts from the
same base policy and RL data.
We instantiate the policy with the native Qwen3-VL architecture and directly
generate future trajectories without explicit Chain-of-Thought reasoning or
additional planning modules.
Based on these experts, we further propose \textbf{Driving-OPD}, a three-stage
specialize-then-integrate framework (Fig.~\ref{fig:framework}) consisting of
supervised fine-tuning, reward-variance-aware RL for expert specialization, and
On-Policy Distillation (OPD) for expert integration.

\subsection{Problem Definition}

Given camera observations $I_{\mathrm{cam}}$, ego states $S_{\mathrm{ego}}$,
and navigation information $L_{\mathrm{nav}}$, autonomous driving aims to
predict a future ego trajectory
\begin{equation}
\mathbf{T}
=
\Phi(I_{\mathrm{cam}}, S_{\mathrm{ego}}, L_{\mathrm{nav}}),
\label{eq:problem_definition}
\end{equation}
where $\mathbf{T}=(\mathbf{w}_1,\ldots,\mathbf{w}_H)$ denotes a sequence of
$H$ future waypoints. We represent the ego states $S_{\mathrm{ego}}$ and
navigation information $L_{\mathrm{nav}}$ as text in the input prompt and
instantiate $\Phi$ with the native Qwen3-VL architecture. Let
$\mathcal{O}=\{I_{\mathrm{cam}},S_{\mathrm{ego}},L_{\mathrm{nav}}\}$ denote
the model input. Trajectory prediction is then formulated as autoregressive
generation in the VLM output space:
\begin{equation}
p_{\theta}(\mathbf{T}\mid\mathcal{O})
=
\prod_{t=1}^{H}
p_{\theta}(\mathbf{w}_t\mid\mathcal{O},\mathbf{w}_{<t}).
\label{eq:autoregressive_trajectory}
\end{equation}

\subsection{VGS-GRPO}

Building on our finding that reward-variance treatment shapes the capabilities
acquired during RL, we propose Variance-Gated Scaling GRPO (VGS-GRPO), which
retains controlled variance-dependent scaling to preserve sensitivity to
fine-grained reward differences. This provides a complementary variance
treatment to Dr.GRPO and yields a progress-oriented specialization.

For each prompt $q$, we sample $K$ completions with rewards
$\{r_{q,i}\}_{i=1}^{K}$ and compute
\begin{equation}
\mu_q
=
\frac{1}{K}\sum_{i=1}^{K} r_{q,i},
\qquad
\sigma_q
=
\operatorname{Std}\left(\{r_{q,i}\}_{i=1}^{K}\right).
\label{eq:group_stats}
\end{equation}
We then define a variance-gating coefficient
\begin{equation}
\beta_q
=
\frac{1}
{1+\exp\left(k(\sigma_q-\tau)\right)},
\label{eq:ravs_beta}
\end{equation}
and use it to control the group-wise scaling factor:
\begin{equation}
s_q
=
\min\left(
\frac{1}
{(1-\beta_q)+\beta_q\sigma_q+\epsilon},
s_{\max}
\right).
\label{eq:ravs_scale}
\end{equation}
The resulting advantage is
\begin{equation}
A_{q,i}^{\mathrm{VGS-GRPO}}
=
s_q\left(r_{q,i}-\mu_q\right).
\label{eq:ravs_advantage}
\end{equation}

We set $\tau=0.06$, which separates the low-variance regime containing
approximately $75.8\%$ of the rollout groups in our training distribution
(Fig.~\ref{fig:reward_variance}(b)), and use $k=40$ to control the transition
between the two regimes. For high-variance groups, $\beta_q$ approaches zero
and the scaling approaches that of Dr.GRPO, preserving their corrective
signals. For low-variance groups, a larger $\beta_q$ retains additional scaling
for fine-grained reward differences, while $s_{\max}=8$ prevents the extreme
amplification of standard GRPO.

As shown in Fig.~\ref{fig:reward_variance}(d), different variance treatments
lead to distinct driving specializations. Dr.GRPO achieves the strongest
collision safety, whereas VGS-GRPO reaches the highest ego progress. We
therefore use the Dr.GRPO policy as the safety expert and the VGS-GRPO policy
as the progress expert for subsequent expert integration.

\subsection{On-Policy Distillation of Complementary Experts}
\label{subsec:on-policy-distillation}

We use On-Policy Distillation (OPD) to integrate the RL experts into a
single policy. Both experts originate from the same base Driving VLA and share
the same architecture and autoregressive output space, allowing their
token-level distributions to directly supervise the student on its own
rollouts.

Let $\pi_\theta$ denote the student policy and $\pi_\phi$ the teacher policy.
OPD can use different distribution-matching objectives, including forward KL,
reverse KL, and Jensen--Shannon divergence (JSD). Following
~\citep{visionopd}, we adopt the symmetric JSD with equal
weighting:
\begin{equation}
m_t
=
\frac{1}{2}\left(\pi_\theta^t+\pi_\phi^t\right),
\qquad
D_{\mathrm{JSD}}^t
=
\frac{1}{2}D_{\mathrm{KL}}\left(\pi_\theta^t\|m_t\right)
+
\frac{1}{2}D_{\mathrm{KL}}\left(\pi_\phi^t\|m_t\right),
\label{eq:jsd}
\end{equation}
where $\pi_\theta^t$ and $\pi_\phi^t$ denote the student and teacher
next-token distributions conditioned on the same student-generated prefix
$(x,y_{<t})$. The distillation objective is
\begin{equation}
\mathcal{L}_{\mathrm{OPD}}
=
\mathbb{E}_{x,\,
y\sim\pi_\theta(\cdot\mid x)}
\left[
\frac{1}{|y|}
\sum_{t=1}^{|y|}
D_{\mathrm{JSD}}^t
\right].
\label{eq:opd}
\end{equation}

We find that the progress expert performs better on most training scenarios,
while the safety expert has clear advantages on a smaller set of
safety-critical cases (see \autoref{app:expert_complementarity}). We therefore initialize the student from the progress
expert and aim to transfer the complementary capability of the safety expert
into this policy.

To identify the scenarios that best represent the strengths of each expert, we
introduce \textbf{Win-Margin-Based Scenario Selection}. For each training scenario
$x$, we evaluate the progress and safety experts and obtain their driving scores
$R_P(x)$ and $R_S(x)$. We define
\begin{equation}
\Delta(x)=R_P(x)-R_S(x),
\label{eq:expert_margin}
\end{equation}
where the sign of $\Delta(x)$ determines the better-performing expert and
$|\Delta(x)|$ measures its winning margin. We divide the scenarios into
progress-winning and safety-winning subsets, rank each subset by the
corresponding winning margin, and select the top 3K scenarios from each,
resulting in a 6K-scenario distillation set.

Distilling only from the safety expert can improve safety but may degrade the
progress capability already present in the initialized student. We therefore
introduce \textbf{Dual-Teacher Routing}: safety-winning scenarios are
supervised by the safety expert, while progress-winning scenarios are
supervised by the progress expert. In this way, the safety expert transfers its
complementary capability without sacrificing the progress strength of the
initialized policy.

\section{Experiments} 

\subsection{EXPERIMENTAL SETUP}  

\paragraph{Benchmarks and Evaluation Metrics.}
We conduct experiments on NAVSIM v1~\citep{navsimv1} and
NAVSIM v2~\citep{navsimv2}. NAVSIM combines real-world sensor data with
simulation-based planning metrics, enabling scalable evaluation of autonomous
driving policies beyond conventional open-loop trajectory errors.
For NAVSIM v1, we train on the \texttt{navtrain} split and evaluate on
\texttt{navtest}, reporting PDMS as the primary metric.
For NAVSIM v2, we evaluate on \texttt{navtest} and report EPDMS, which extends
PDMS with additional safety, rule-compliance, and comfort metrics.
Detailed definitions of the evaluation metrics are provided in
Appendix~\ref{app:evaluation_metrics}.

\paragraph{Implementation Details.}
\label{par:implementation_details}
We use Qwen3-VL-4B as the base model and adopt a three-stage training pipeline
consisting of SFT, RL, and OPD. In the SFT stage, the model is trained for
3 epochs on 103K \texttt{navtrain} expert trajectories. For RL, we first run
inference with the SFT model on the training set and construct a 12K-sample RL
subset through stratified sampling, which includes all identified bad cases
together with samples stratified by ego-progress intervals. Starting from the
same SFT checkpoint, we separately apply VGS-GRPO and Dr.GRPO for 3 epochs to obtain the progress expert and the safety expert. Following the
scenario-selection strategy described in Sec.~\ref{subsec:on-policy-distillation}, we then select 3K scenarios
for each expert, resulting in a 6K-sample distillation set. Finally, the
progress expert is used to initialize the student, which is further trained
with dual-teacher OPD for 2 epochs.

\begin{table*}[t!]
    \centering
    \small
    \caption{\textbf{Performance comparison on NAVSIM v1 \texttt{navtest}.}
    We compare Driving-OPD with representative methods across major driving paradigms.}
    \label{tab:navsim_v1_comparison}

    \setlength{\tabcolsep}{3.0pt}
    \begin{tabular}{@{}>{\raggedright\arraybackslash}m{2.2cm}llccccc>{\columncolor{gray!12}}c@{}}
        \toprule
        Method Family & Method & Venue &
        NC$\uparrow$ & DAC$\uparrow$ & TTC$\uparrow$ &
        Comf.$\uparrow$ & EP$\uparrow$ & \textbf{PDMS$\uparrow$} \\
        \midrule

        \multirow{4}{2.2cm}{Autoregressive VLA}
        & AutoVLA~\citep{autovla}
        & NeurIPS'25
        & 98.4 & 95.6 & \textbf{98.0} & \underline{99.9} & 81.9 & 89.1 \\

        & Curious-VLA~\citep{curiousvla}
        & CVPR'26 F
        & 98.4 & 96.9 & \underline{97.9} & 98.1 & 88.5 & 90.3 \\

        & DriveTeach-VLA~\citep{driveteachvla}
        & ECCV'26
        & 98.5 & 96.9 & \underline{97.9} & 98.2 & 88.5 & 90.4 \\

        & DriveMA-4B~\citep{drivema}
        & arXiv'26
        & 98.7 & 97.8 & 95.5 & \underline{99.9} & 86.7 & 91.2 \\

        \midrule

        \multirow{4}{2.2cm}{World Model / WAM}
        & WoTE~\citep{wote}
        & ICCV'25
        & 98.5 & 96.8 & 94.9 & \underline{99.9} & 81.9 & 88.3 \\

        & DriveVLA-W0~\citep{drivevlaw0}
        & ICLR'26
        & 98.7 & \textbf{99.1} & 95.3 & 99.3 & 83.3 & 90.2 \\

        & DriveWorld-VLA~\citep{driveworldvla}
        & arXiv'26
        & \textbf{99.1} & 98.2 & 96.1 & \textbf{100.0} & 85.9 & 91.3 \\

        & Discrete-WAM~\citep{discretewam}
        & arXiv'26
        & 98.8 & 98.4 & 95.3 & \textbf{100.0} & 88.7 & \underline{92.2} \\

        \midrule

        \multirow{4}{2.2cm}{Diffusion / Flow Matching}
        & DiffusionDrive~\citep{diffusiondrive}
        & CVPR'25
        & 98.2 & 96.2 & 94.7 & \textbf{100.0} & 82.2 & 88.1 \\

        & ReCogDrive~\citep{recogdrive}
        & ICLR'26
        & 97.9 & 97.3 & 94.9 & \textbf{100.0} & 87.3 & 90.8 \\

        & DriveLaW~\citep{drivelaw}
        & CVPR'26
        & \underline{99.0} & 97.1 & 96.7 & \textbf{100.0} & 81.3 & 89.1 \\

        & DiffusionDriveV2~\citep{diffusiondrivev2}
        & arXiv'25
        & 98.3 & 97.9 & 94.8 & \underline{99.9} & 87.5 & 91.2 \\

        \midrule

        \multirow{3}{2.2cm}{\textbf{Ours}}
        & Progress Expert
        & --
        & 97.6 & 97.3 & 91.5 & \textbf{100.0} & \textbf{90.3} & 90.6 \\

        & Safety Expert
        & --
        & \textbf{99.1} & \underline{98.5} & 96.6 & \underline{99.9} & 86.0 & 91.8 \\

        & \cellcolor{gray!12}\textbf{Driving-OPD}
        & \cellcolor{gray!12}--
        & \cellcolor{gray!12}\underline{99.0}
        & \cellcolor{gray!12}98.3
        & \cellcolor{gray!12}96.5
        & \cellcolor{gray!12}\textbf{100.0}
        & \cellcolor{gray!12}\underline{88.8}
        & \cellcolor{gray!12}\textbf{92.8} \\

        \bottomrule
    \end{tabular}
\end{table*}

\begin{table*}[t!]
    \centering
    \small
    \caption{\textbf{Performance comparison on NAVSIM v2 \texttt{navtest}.}
    EPDMS$^{*}$ denotes results computed with the original NAVSIM v2
    evaluation code before the human-behavior filtering fix, while EPDMS
    denotes results under the corrected protocol.}
    \label{tab:navsim_v2_comparison}

    \setlength{\tabcolsep}{2.0pt}
    \resizebox{\textwidth}{!}{%
    \begin{tabular}{@{}>{\raggedright\arraybackslash}m{2.2cm}lcccccccccc>{\columncolor{gray!12}}c@{}}
        \toprule
        Method Family & Method &
        NC$\uparrow$ & DAC$\uparrow$ & DDC$\uparrow$ & TLC$\uparrow$ &
        EP$\uparrow$ & TTC$\uparrow$ & LK$\uparrow$ & HC$\uparrow$ &
        EC$\uparrow$ & EPDMS$^{*}\uparrow$ & \textbf{EPDMS$\uparrow$} \\
        \midrule

        \multirow{2}{2.2cm}{Autoregressive VLA}
        & Curious-VLA~\citep{curiousvla}
        & 98.4 & 96.9 & 99.2 & \textbf{99.8}
        & 88.5 & 97.9 & 96.9 & 98.1 & 81.5
        & -- & 85.3 \\

        & ELF-VLA~\citep{elfvla}
        & \underline{98.9} & 98.1 & 99.4 & \textbf{99.8}
        & 88.5 & \underline{98.4} & 96.9 & \textbf{98.3} & 87.2
        & -- & 87.1 \\

        \midrule

        \multirow{4}{2.2cm}{World Model / WAM}
        & Epona~\citep{epona}
        & 97.1 & 95.7 & 99.3 & \underline{99.7}
        & 88.6 & 96.3 & 97.0 & 98.0 & 67.8
        & -- & 85.1 \\

        & DriveVLA-W0~\citep{drivevlaw0}
        & 98.5 & \textbf{99.1} & 98.0 & \underline{99.7}
        & 86.4 & 98.1 & 93.2 & 97.9 & 58.9
        & 86.1 & -- \\

        & DreamerAD~\citep{dreamerad}
        & 98.0 & 97.2 & \underline{99.5} & \textbf{99.8}
        & 87.8 & 97.4 & \textbf{97.5} & \textbf{98.3} & 72.4
        & -- & 87.7 \\

        & Discrete-WAM~\citep{discretewam}
        & 98.5 & 98.2 & \textbf{99.7} & \textbf{99.8}
        & \underline{90.5} & 97.9 & 97.2 & \textbf{98.3} & 78.1
        & \underline{87.0} & \underline{90.4} \\

        \midrule

        \multirow{4}{2.2cm}{Diffusion / Flow Matching}
        & DiffusionDrive~\citep{diffusiondrive}
        & 98.2 & 95.9 & 99.4 & \textbf{99.8}
        & 87.5 & 97.3 & 96.8 & \textbf{98.3} & \underline{87.7}
        & -- & 84.5 \\

        & ReCogDrive~\citep{recogdrive}
        & 98.3 & 95.2 & \underline{99.5} & \textbf{99.8}
        & 87.1 & 97.5 & 96.6 & \textbf{98.3} & 86.5
        & 83.6 & -- \\

        & WAM-Flow~\citep{wamflow}
        & 98.5 & 94.5 & \underline{99.5} & \textbf{99.8}
        & 86.9 & 96.8 & \underline{97.4} & 97.6 & 73.9
        & 84.7 & -- \\

        & DiffusionDriveV2~\citep{diffusiondrivev2}
        & 97.7 & 96.6 & 99.2 & \textbf{99.8}
        & 88.9 & 97.2 & 96.0 & 97.8 & \textbf{91.0}
        & 85.5 & 87.5 \\

        \midrule

        \textbf{Ours}
        & \cellcolor{gray!12}\textbf{Driving-OPD}
        & \cellcolor{gray!12}\textbf{99.0}
        & \cellcolor{gray!12}\underline{98.3}
        & \cellcolor{gray!12}99.2
        & \cellcolor{gray!12}\underline{99.7}
        & \cellcolor{gray!12}\textbf{91.3}
        & \cellcolor{gray!12}\textbf{98.8}
        & \cellcolor{gray!12}96.9
        & \cellcolor{gray!12}\underline{98.2}
        & \cellcolor{gray!12}83.2
        & \cellcolor{gray!12}\textbf{87.8}
        & \cellcolor{gray!12}\textbf{91.4} \\

        \bottomrule
    \end{tabular}%
    }
\end{table*}

\subsection{Main Results}

\begin{figure*}[t!]
    \centering
    \includegraphics[width=0.91\textwidth]{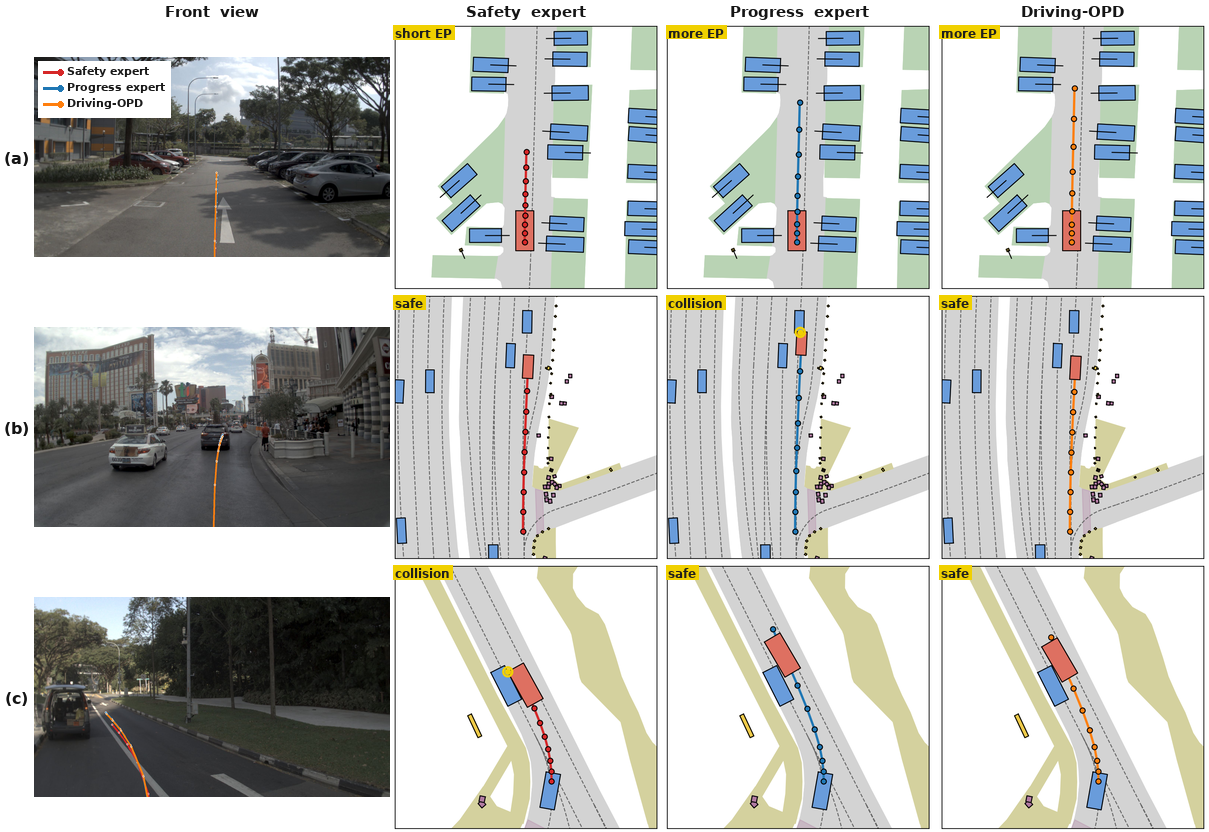}
    \vspace{-1mm}
    \caption{\textbf{Qualitative comparison of the two RL experts and Driving-OPD.}
    (a) The progress expert achieves larger ego progress.
    (b) The safety expert avoids a collision made by the progress expert.
    (c) The progress expert avoids a collision missed by the safety expert.
    Driving-OPD integrates the complementary strengths of both experts.}
    \vspace{-2mm}
    \label{fig:qualitative_results}
\end{figure*}

\paragraph{Results on NAVSIM.}
Tabs.~\ref{tab:navsim_v1_comparison} and~\ref{tab:navsim_v2_comparison}
report the results on NAVSIM v1 and NAVSIM v2, respectively.
We compare Driving-OPD with representative methods across major driving
paradigms, including world-model-based methods, diffusion- or flow-matching-based
trajectory planners, and autoregressive Driving VLAs. The two RL experts retain complementary strengths on NAVSIM v1.
Integrating them through OPD further improves the overall PDMS to 92.8,
surpassing either expert individually.
Driving-OPD therefore establishes a new state of the art among purely
autoregressive Driving VLAs while remaining competitive with recent
world-model-based and diffusion-based approaches.
Fig.~\ref{fig:qualitative_results} visualizes the behaviors of the two experts and the resulting Driving-OPD policy.

On NAVSIM v2, Driving-OPD further achieves 91.4 EPDMS on the
\texttt{navtest} split under the corrected evaluation protocol. Although our
RL training still uses the NAVSIM v1-style PDMS as the reward and is not
specifically adapted to the v2 EPDMS formulation, the resulting policy
maintains strong performance. This suggests that the learned policy remains robust to changes in the
evaluation metric beyond the reward used during RL training.

\subsection{ABLATION EXPERIMENTS}

We conduct ablation studies on both the RL and OPD stages. All reported
ablation results are evaluated on the full NAVSIM v1 \texttt{navtest} split.

\paragraph{Ablation on RL.}
Tab.~\ref{tab:ablation_rl} compares different RL strategies under the same
training data and optimization budget.
Standard GRPO suffers from substantial performance degradation, whereas
simply bounding its scaling factor recovers the PDMS from 75.9 to 91.8.
Dr.GRPO and VGS-GRPO also maintain strong overall performance, achieving
PDMS scores of 91.8 and 90.6, respectively, while showing different strengths
across driving metrics.
These results demonstrate that controlling variance-dependent scaling is
important for stable RL optimization, and that different variance treatments
lead to different policy behaviors.

\begin{table*}[t]
\centering
\noindent
%
\begin{minipage}[t]{0.46\linewidth}
    \centering
    \captionof{table}{
    \textbf{Ablation on reward-variance-aware RL.}
    All RL variants are initialized from the same SFT checkpoint
    and trained with the same RL data and number of optimization steps.
    }
    \label{tab:ablation_rl}

    \vspace{1mm}
    \scriptsize
    \setlength{\tabcolsep}{2.0pt}
    \renewcommand{\arraystretch}{1.08}

    \resizebox{\linewidth}{!}{%
    \begin{tabular}{@{}lcccccc@{}}
        \toprule
        Method
        & PDMS$\uparrow$
        & NC$\uparrow$
        & DAC$\uparrow$
        & EP$\uparrow$
        & TTC$\uparrow$
        & Comf.$\uparrow$ \\
        \midrule

        SFT
        & 88.8
        & 98.9
        & 96.1
        & 82.4
        & 96.2
        & \textbf{100.0} \\

        GRPO
        & 75.9
        & 87.4
        & 93.8
        & 81.3
        & 73.1
        & 99.9 \\

        \midrule

        GRPO + Cap
        & \textbf{91.8}
        & 98.3
        & 98.0
        & 89.1
        & 94.5
        & \textbf{100.0} \\

        Dr.GRPO
        & \textbf{91.8}
        & \textbf{99.1}
        & \textbf{98.5}
        & 86.0
        & \textbf{96.6}
        & 99.9 \\

        VGS-GRPO
        & 90.6
        & 97.6
        & 97.3
        & \textbf{90.3}
        & 91.5
        & \textbf{100.0} \\

        \bottomrule
    \end{tabular}%
    }
\end{minipage}%
\hspace{0.012\linewidth}%
\begin{minipage}[t]{0.52\linewidth}
    \centering
    \captionof{table}{
    \textbf{Ablation on On-Policy Distillation.}
    We ablate the divergence objective, win-margin-based data selection,
    and dual-teacher routing.
    }
    \label{tab:ablation_opd}

    \vspace{1mm}
    \scriptsize
    \setlength{\tabcolsep}{1.7pt}
    \renewcommand{\arraystretch}{1.08}

    \resizebox{\linewidth}{!}{%
    \begin{tabular}{@{}lcc@{\hspace{2pt}}|@{\hspace{2pt}}cccccc@{}}
        \toprule
        Divergence
        & \shortstack{Win-\\Margin}
        & \shortstack{Dual-\\T.}
        & PDMS$\uparrow$
        & NC$\uparrow$
        & DAC$\uparrow$
        & EP$\uparrow$
        & TTC$\uparrow$
        & Comf.$\uparrow$ \\
        \midrule

        JSD
        & \checkmark
        & \checkmark
        & \textbf{92.8}
        & 99.0
        & 98.3
        & 88.8
        & 96.5
        & \textbf{100.0} \\

        Forward KL
        & \checkmark
        & \checkmark
        & \textbf{92.8}
        & 98.9
        & 98.3
        & 89.5
        & 95.8
        & 99.9 \\

        Reverse KL
        & \checkmark
        & \checkmark
        & 92.6
        & 99.1
        & 98.3
        & 88.4
        & 96.5
        & \textbf{100.0} \\

        \midrule

        JSD
        & $\times$
        & \checkmark
        & 92.5
        & 98.8
        & 98.0
        & \textbf{89.6}
        & 95.6
        & \textbf{100.0} \\

        JSD
        & \checkmark
        & $\times$
        & 92.0
        & \textbf{99.2}
        & \textbf{98.6}
        & 86.0
        & \textbf{96.9}
        & 99.9 \\

        \bottomrule
    \end{tabular}%
    }
\end{minipage}

\end{table*}

\begin{table*}[t]
\centering
\caption{
\textcolor{blue}{
\textbf{Ablation on the distillation data ratio in OPD.}
The total distillation data is fixed at 6K.
$\Delta$ PDMS is measured relative to the 3:3 setting.
}
}
\label{tab:ablation_ratio}

\vspace{1mm}
\scriptsize
\setlength{\tabcolsep}{5pt}
\renewcommand{\arraystretch}{1.08}

\resizebox{\textwidth}{!}{
{\color{blue}
\begin{tabular}{@{}lccccccc@{}}
\toprule
Progress Expert : Safety Expert
& PDMS$\uparrow$
& NC$\uparrow$
& DAC$\uparrow$
& EP$\uparrow$
& TTC$\uparrow$
& Comf.$\uparrow$
& $\Delta$ PDMS \\
\midrule

1:5
& 92.5
& \textbf{99.1}
& \textbf{98.6}
& 87.4
& 96.7
& 99.9
& -0.3 \\

2:4
& 92.6
& \textbf{99.1}
& 98.3
& 88.2
& \textbf{96.8}
& \textbf{100.0}
& -0.2 \\

3:3
& \textbf{92.8}
& 99.0
& 98.3
& 88.8
& 96.5
& \textbf{100.0}
& -- \\

4:2
& 92.7
& 99.0
& 98.1
& 89.8
& 95.8
& \textbf{100.0}
& -0.1 \\

5:1
& 92.4
& 98.7
& 97.8
& \textbf{90.1}
& 95.1
& 99.9
& -0.4 \\

\bottomrule
\end{tabular}
}
}
\end{table*}

\paragraph{Ablation on On-Policy Distillation.}
Tab.~\ref{tab:ablation_opd} evaluates the main design choices in our OPD
stage. For the distillation objective, JSD and forward KL achieve the same
final PDMS of 92.8, while reverse KL performs slightly worse at 92.6. We adopt JSD as it maintains relatively strong  performance in the later stage of distillation (Fig.~\ref{fig:additional_analysis}(a)). For data selection, Win-Margin-Based Data Selection improves
PDMS from 92.5 to 92.8 compared with random sampling from the corresponding
expert-winning subsets, showing the benefit of prioritizing scenarios with
larger expert advantages. Finally, using only the safety teacher improves
safety-related metrics but substantially reduces EP to 86.0. Dual-Teacher
Routing retains supervision from the progress expert while introducing the
complementary safety supervision, leading to the best overall PDMS of 92.8.

\paragraph{\textcolor{blue}{Ablation on Distillation Data Ratio.}}

\textcolor{blue}{
We further investigate the effect of different distillation data ratios in OPD. 
Keeping the total distillation data fixed at 6K, we adopt win-margin-based 
selection and vary the proportions of data assigned to the progress and safety 
experts during distillation (Tab.~\ref{tab:ablation_ratio}). As the proportion of 
progress-expert data increases, EP gradually improves, while safety-related 
metrics generally decrease. The balanced 3:3 ratio achieves the highest PDMS 
of 92.8, providing a favorable trade-off between driving progress and safety. 
This indicates that the trade-off between driving progress and safety can be adjusted by controlling the data ratio during distillation.
}

\subsection{Progress Expert Selection for OPD}

Although GRPO+Cap achieves a higher standalone PDMS than VGS-GRPO
(91.8 vs.~90.6), VGS-GRPO exhibits a stronger progress specialization,
reaching an EP of 90.3 compared with 89.1 for GRPO+Cap.
To directly evaluate their suitability as the progress expert, we replace
VGS-GRPO with GRPO+Cap and apply the same Win-Margin-Based Scenario Selection
and Dual-Teacher Routing strategy.
The resulting policy achieves 92.4 PDMS, lower than the 92.8 obtained with
VGS-GRPO.
This confirms that stronger complementary specialization, rather than higher
standalone PDMS, is more beneficial for expert integration.

\subsection{\textcolor{blue}{Comparison with Continued RL}}

\textcolor{blue}{
To examine whether the gains of OPD can be attributed simply to
additional training, we continue RL training of the original progress
and safety expert models for 2 additional epochs using VGS-GRPO and
Dr.GRPO, respectively, on the same 6K scenarios used for OPD. As shown in Tab.~\ref{tab:continued_rl}, the continued-training results remain consistent with the characteristic
optimization tendencies of the respective RL algorithms. Specifically,
further training the safety expert with Dr.GRPO enhances its
safety-related performance, while slightly compromising its
progress-related performance. In contrast, further training the
progress expert with VGS-GRPO preserves its progress-related
performance while also improving its safety-related performance
to some extent. Nevertheless, Driving-OPD achieves the best
overall performance.
}

\begin{table*}[t]
\centering
\caption{
\textcolor{blue}{
\textbf{Comparison between Driving-OPD and continued RL training.}
Continued RL uses the same 6K scenarios and number of training epochs as OPD.
}
}
\label{tab:continued_rl}

\vspace{1mm}
\scriptsize
\setlength{\tabcolsep}{5pt}
\renewcommand{\arraystretch}{1.08}

\resizebox{\textwidth}{!}{
{\color{blue}
\begin{tabular}{@{}llcccccc@{}}
\toprule
Model
& Training Procedure
& PDMS$\uparrow$
& NC$\uparrow$
& DAC$\uparrow$
& EP$\uparrow$
& TTC$\uparrow$
& Comf.$\uparrow$ \\
\midrule

Progress Expert
& Continued VGS-GRPO
& 92.4
& 98.7
& 97.4
& \textbf{90.4}
& 95.4
& 99.8 \\

Safety Expert
& Continued Dr.GRPO
& 92.1
& \textbf{99.4}
& \textbf{98.7}
& 85.1
& \textbf{97.9}
& 99.9 \\

\midrule

Driving-OPD
& Dual-Teacher OPD
& \textbf{92.8}
& 99.0
& 98.3
& 88.8
& 96.5
& \textbf{100.0} \\

\bottomrule
\end{tabular}
}
}
\end{table*}

\begin{figure}[t]
    \centering
    \includegraphics[width=\linewidth]{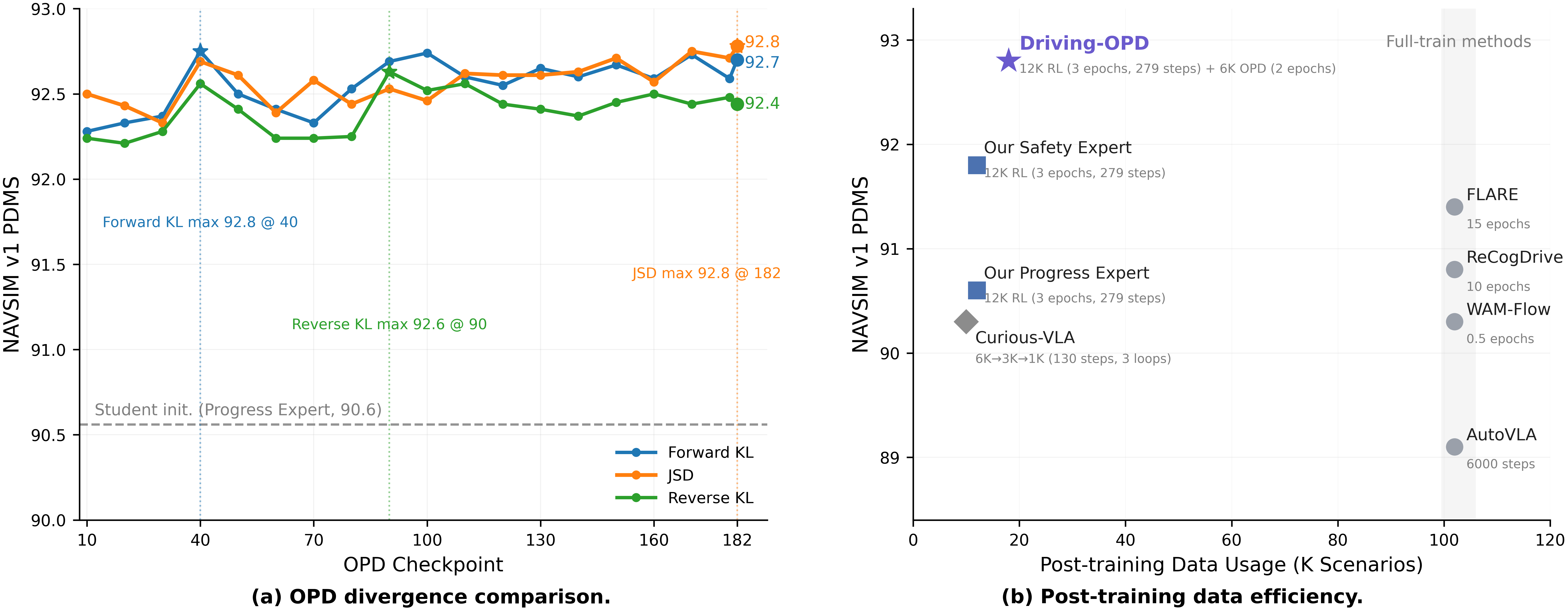}
    \vspace{-1mm}
    \caption{\textbf{Additional analyses of Driving-OPD.}}
    \label{fig:additional_analysis}
\end{figure}

\subsection{Data Efficiency}
We further compare with representative methods whose RL training recipes are
publicly available~\citep{curiousvla, autovla, flare, recogdrive, wamflow}, as
shown in Fig.~\ref{fig:additional_analysis}(b).
Unlike Curious-VLA, which repeatedly performs policy-dependent offline rollouts
and diversity-aware scenario resampling over three ADAS rounds
(6K$\rightarrow$3K$\rightarrow$1K), both of our RL experts are trained on the
same fixed 12K subset obtained through simple one-time score-based filtering.
Despite this simpler data pipeline, Driving-OPD achieves strong performance
with substantially fewer unique post-training scenarios than full-data RL
methods.

\section{Conclusion}

In this work, we presented Driving-OPD, a post-training framework for
autoregressive Driving VLAs. We showed that variance-dependent scaling in
standard GRPO can cause substantial optimization imbalance, while different
reward-variance treatments lead to distinct driving specializations. Based on
this observation, Dr.GRPO and our VGS-GRPO learn complementary safety- and
progress-oriented experts, which are further integrated through On-Policy
Distillation. Extensive experiments on NAVSIM v1 and v2 demonstrate strong
driving performance. Notably, Driving-OPD directly generates trajectories
autoregressively in the VLM output space, without explicit Chain-of-Thought
reasoning or additional planning modules. We hope this work encourages further
exploration of specialized RL post-training and expert integration for Driving
VLAs.

\subsection*{AI use statement}

Generative AI tools were used to assist with language editing, including improving the clarity, concision, and organization of the manuscript; literature search and organization; and code implementation and debugging. All AI-assisted outputs, including text and code, were carefully reviewed and verified by the authors. The authors take full responsibility for the content of the final manuscript and the correctness of the implementation.

\subsection*{Reproducibility Statement}

Our experiments are based on the publicly available Qwen3-VL model and the
public NAVSIM dataset. The implementation details are described in
\hyperref[par:implementation_details]{Implementation Details} paragraph, while additional information on the RL
data subset and scenario selection is provided in
Appendix~\ref{app:rl_subset}. Detailed training settings and hyperparameters
are provided in Appendix~\ref{app:training_details}. Together, these sections
document the settings used in our experiments and are intended to facilitate
reproduction of the reported results.

\bibliography{iclr2027_conference}
\bibliographystyle{iclr2027_conference}

\appendix

\section*{Appendix}

\section{Analysis of Reward Variance and Advantage Magnitude}
\label{app:variance_emphasis}

To further examine how reward variance affects the advantage magnitude induced by
different advantage formulations, we analyze 35,712 rollout groups collected
during RL training and divide them into five bins according to the group reward
standard deviation $\sigma$. For a rollout group $g$, let
\begin{equation}
\Delta_{g,i}=r_{g,i}-\mu_g,
\end{equation}
where $r_{g,i}$ is the reward of the $i$-th rollout and $\mu_g$ is the group
mean reward. Under an advantage formulation $m$, the resulting advantage can
be written as
\begin{equation}
A_{g,i}^{(m)}=s_g^{(m)}\Delta_{g,i},
\end{equation}
where $s_g^{(m)}$ denotes the corresponding group-wise scale factor.
To compare how different formulations behave across rollout groups with different
reward variances, we analyze the absolute advantage magnitude $|A|$.

\begin{figure}[t!]
    \centering
    \includegraphics[width=\linewidth]{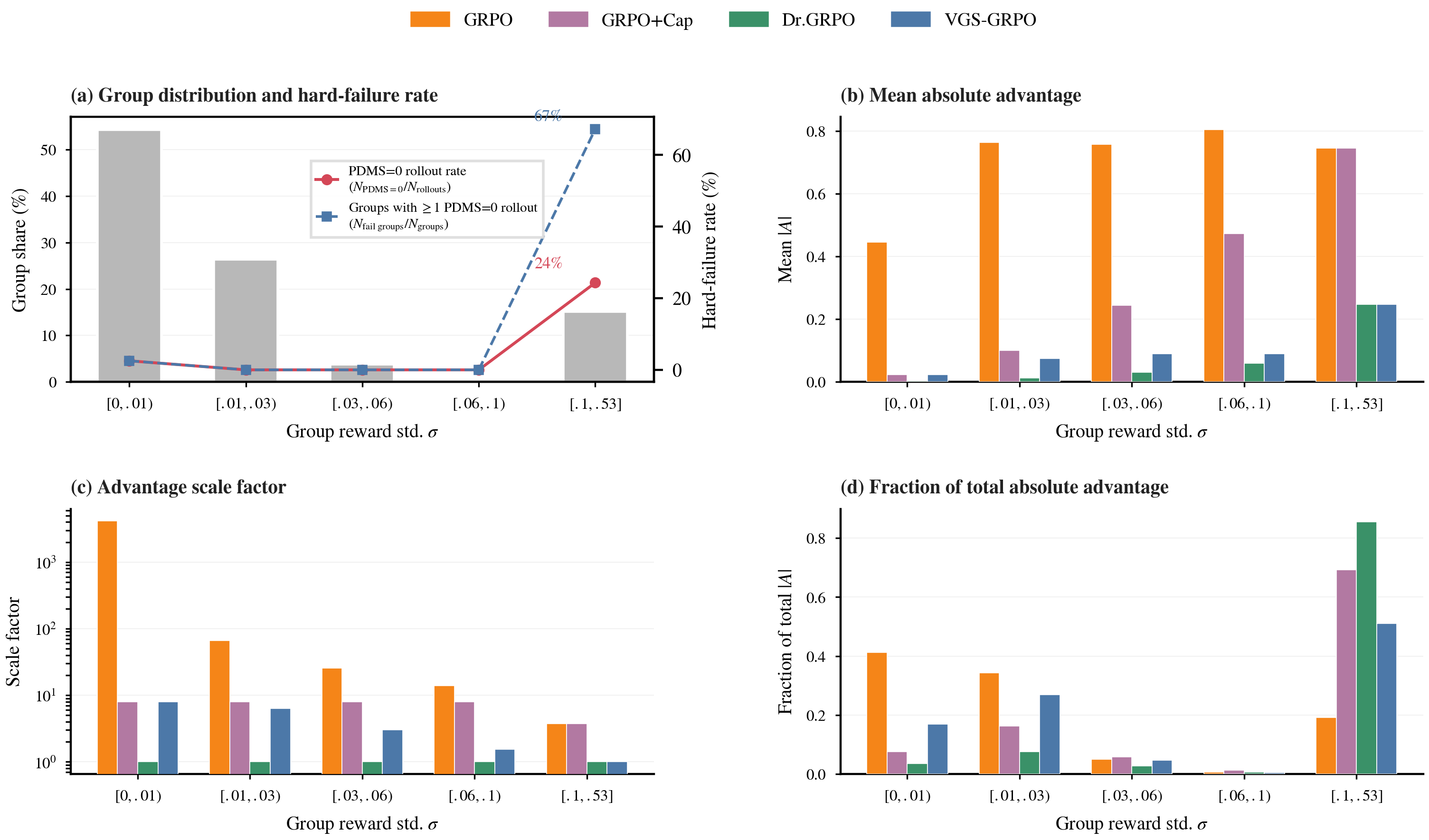}
    \caption{\textbf{Reward variance and advantage magnitude.}
    (a) Group distribution and hard-failure rates across reward-variance bins.
    High-variance groups are substantially more likely to contain PDMS$=0$
    rollouts.
    (b) Mean absolute advantage under different advantage formulations.
    (c) Mean scale factor applied to $r-\mu$.
    (d) Fraction of the total absolute advantage contributed by each variance
    bin.}
    \label{fig:variance_emphasis}
\end{figure}

Fig.~\ref{fig:variance_emphasis} summarizes how different reward-variance
treatments reshape advantage magnitudes across variance regimes.

\paragraph{(a) Group distribution and hard-failure rates.}
All-zero groups have the smallest possible reward variance, but they do not
produce a learning signal because every rollout receives the same reward.
We therefore exclude these groups from the following statistics.
Panel (a) reports the distribution of the remaining rollout groups together
with two failure statistics: the fraction of rollouts with PDMS$=0$ and the
fraction of groups containing at least one PDMS$=0$ rollout. Both statistics
increase substantially in the high-variance regime. Since PDMS$=0$
corresponds to a hard failure caused by either NC or DAC, high reward variance
is more strongly associated with groups containing safety-critical failures.
In contrast, lower-variance groups mainly reflect finer reward differences
among otherwise successful rollouts.

\paragraph{(b) Mean absolute advantage.}
We first measure the typical absolute advantage magnitude within
each variance bin. Let $\mathcal{G}_b$ denote the set of rollout groups assigned
to bin $b$. For each group, we average the absolute advantage over its $K$
rollouts and then average over all groups in the bin:
\begin{equation}
\overline{|A|}_{b}^{(m)}
=
\frac{1}{|\mathcal{G}_b|}
\sum_{g\in\mathcal{G}_b}
\frac{1}{K}
\sum_{i=1}^{K}
\left|A_{g,i}^{(m)}\right|.
\label{eq:mean_abs_adv}
\end{equation}
This quantity characterizes the typical per-rollout advantage magnitude in a
variance regime and is independent of how many groups fall into that bin.
Standard GRPO produces large absolute advantages even for low-variance groups,
making their magnitudes comparable to those of high-variance groups despite
much smaller underlying reward differences. Dr.GRPO removes this
variance-dependent amplification and therefore keeps low-variance advantages
substantially smaller. GRPO+Cap and VGS-GRPO retain controlled amplification
in the low-variance regime.

\paragraph{(c) Advantage scale factor.}
Panel (c) isolates the scaling mechanism by directly measuring how strongly
the centered reward $\Delta_{g,i}$ is multiplied. We report the average
group-wise scale factor within each variance bin:
\begin{equation}
\overline{s}_{b}^{(m)}
=
\frac{1}{|\mathcal{G}_b|}
\sum_{g\in\mathcal{G}_b}
s_g^{(m)}.
\label{eq:mean_adv_scale}
\end{equation}
Standard GRPO applies extremely large scaling when $\sigma$ is small because
of its $1/\sigma$ normalization, reaching an average scale of 4138 in the
lowest-variance bin. The scale then decreases rapidly as $\sigma$ increases.
GRPO+Cap bounds this amplification with a maximum scale of 8, whereas
Dr.GRPO removes variance-dependent scaling entirely and uses a constant scale
of 1. VGS-GRPO also bounds the maximum scale at 8, but gradually reduces the
scaling as reward variance increases. It therefore preserves greater
sensitivity to fine-grained low-variance reward differences without the
extreme amplification of standard GRPO.

\paragraph{(d) Fraction of total absolute advantage.}
Finally, Panel (d) measures the share of the total absolute advantage assigned
to each variance regime. For each bin, we sum the absolute advantages of all
rollouts in that bin and normalize by the corresponding sum over all rollout
groups:
\begin{equation}
C_b^{(m)}
=
\frac{
\displaystyle
\sum_{g\in\mathcal{G}_b}
\sum_{i=1}^{K}
\left|A_{g,i}^{(m)}\right|
}{
\displaystyle
\sum_{g}
\sum_{i=1}^{K}
\left|A_{g,i}^{(m)}\right|
}.
\label{eq:abs_adv_fraction}
\end{equation}
Unlike Panel (b), this quantity depends on both the typical advantage magnitude
and the number of groups in each variance regime. It therefore captures how
the aggregate absolute-advantage magnitude is distributed across the training
data.

Standard GRPO assigns 75.4\% of the total absolute advantage to groups with
$\sigma<0.03$, concentrating most of the aggregate absolute advantage in the low-variance
regime. In contrast, Dr.GRPO assigns 85.6\% to the high-variance regime with
$\sigma\geq0.1$, where hard failures occur much more frequently. GRPO+Cap
also shifts a larger share of the total absolute advantage toward high-variance groups, with 69.2\% of the total
absolute advantage in this regime. VGS-GRPO produces a more balanced
allocation: 51.1\% lies in the high-variance regime, while 43.8\% is retained
in the two lowest-variance bins. These distinct distributions of absolute
advantage are consistent with the safety-oriented specialization of Dr.GRPO and the
stronger progress-oriented specialization of VGS-GRPO observed in the main
experiments.

\section{\textcolor{blue}{Why Low-Variance Groups Emphasize Fine-Grained EP Differences}}
\label{app:low_variance_ep}

\textcolor{blue}{
According to the official NAVSIM PDMS scoring formula, EP and
TTC have the same weight (5/12), but differ in granularity:
EP is continuous, whereas TTC is binary ($\{0,1\}$). NC and
DAC introduce additional discontinuities through multiplicative
zeroing, while Comfort contributes little variation since
nearly all trajectories satisfy this criterion.
}

\textcolor{blue}{
To examine their effects on rollout variance, we analyze the
on-policy rollout groups of VGS-GRPO with $K=8$. We categorize
the groups according to their TTC outcomes and report the
corresponding reward variance statistics in
Tab.~\ref{tab:reward_variance}.
}

\begin{table}[t]
\centering
\caption{
\textcolor{blue}{
\textbf{Reward variance under different TTC patterns in VGS-GRPO rollout groups.}
}
}
\label{tab:reward_variance}

\vspace{1mm}
\scriptsize
\setlength{\tabcolsep}{3pt}
\renewcommand{\arraystretch}{1.08}

{\color{blue}
\begin{tabular*}{0.98\linewidth}{@{\extracolsep{\fill}}p{0.48\linewidth}ccc@{}}
\toprule
Rollout Group Pattern
& Proportion
& Mean $\sigma$
& Median $\sigma$ \\
\midrule

All TTC = 1
& 62.90\% & 0.011 & 0.008 \\

All TTC = 0
& 1.60\% & 0.013 & 0 \\

Mixed TTC (0/1)
& 18.90\% & 0.186 & 0.193 \\

All-zero reward (invalid-gradient groups)
& 16.60\% & 0 & 0 \\

\midrule
Total
& 100.00\% & -- & -- \\
\bottomrule
\end{tabular*}
}
\end{table}

\textcolor{blue}{
Groups with mixed TTC states exhibit substantially higher
reward variance, whereas groups with uniform TTC states
(all 0 or all 1) exhibit similarly low variance. This suggests
that although TTC and EP have identical scoring weights,
advantage scaling in low-variance groups primarily acts on
the fine-grained differences provided by continuous EP.
Moreover, NC and TTC both reflect collision-related safety,
suggesting a degree of synergy between these two metrics.
}

\textcolor{blue}{
These findings also explain the distinct optimization
tendencies of the two methods: VGS-GRPO preferentially
amplifies low-variance groups dominated by EP differences,
whereas Dr.GRPO retains the relative contribution of larger
advantage signals from high-variance groups, which are mainly
associated with safety-related metrics. Consequently,
VGS-GRPO exhibits stronger EP performance, whereas Dr.GRPO
achieves higher scores on safety-related metrics, including
NC, DAC, and TTC.
}

\section{\textcolor{blue}{Further Analysis of VGS-GRPO}}
\label{app:vgs_analysis}

\subsection{\textcolor{blue}{Analysis of Advantage Scaling Behavior}}
\label{app:advantage_scaling}

\textcolor{blue}{
We analyze the advantage scaling behavior of VGS-GRPO to
further understand its design. The variance gate is controlled
by three hyperparameters: $\tau$, $k$, and $s_{\max}$.
The parameter $\tau$ determines the transition threshold of
the variance gate. Increasing $\tau$ extends the range of groups
receiving stronger variance-dependent scaling to those with
higher reward variance, whereas decreasing $\tau$ restricts
this effect to lower-variance groups. The parameter $k$
controls the sharpness of the transition: increasing $k$
makes the transition sharper, strengthening the preferential
scaling of low-variance groups, while decreasing $k$ produces
a smoother transition. Finally, $s_{\max}$ sets the upper
bound of the advantage scaling factor to prevent excessive
amplification.
}

\textcolor{blue}{
We set $\tau=0.06$ based on training-distribution statistics,
where approximately 75.8\% of rollout groups have a within-group
standard deviation below this threshold. We empirically set
$k=40$ and use $s_{\max}=8$, matching the scaling upper bound
of GRPO+Cap.
}

\textcolor{blue}{
To further examine the effect of the variance gate, we compare
the advantage scaling factors produced by GRPO+Cap and VGS-GRPO
on the same non-zero-variance rollout groups collected under
GRPO+Cap. Specifically, we apply the VGS-GRPO scaling mechanism
to these groups and compare the resulting scaling factor
distributions with those of GRPO+Cap, as reported in
Tab.~\ref{tab:advantage_scaling}.
}

\begin{table}[t]
\centering
\caption{
\textcolor{blue}{
\textbf{Distribution of advantage scaling factors in GRPO+Cap and VGS-GRPO.}
VGS-GRPO scaling factors are computed on the non-zero-variance
rollout groups collected under GRPO+Cap.
}
}
\label{tab:advantage_scaling}

{\color{blue}
\begin{tabular*}{0.88\linewidth}{@{\extracolsep{\fill}}lcc@{}}
\toprule
Scaling Factor & GRPO+Cap (\%) & VGS-GRPO (\%) \\
\midrule
$\approx 1$ & 1.6 & 20.3 \\
$[2,3)$ & 8.4 & 1.7 \\
$[3,4)$ & 2.8 & 3.1 \\
$[4,5)$ & 1.7 & 4.9 \\
$[5,6)$ & 1.6 & 7.3 \\
$[6,7)$ & 1.9 & 10.4 \\
$[7,8)$ & 1.2 & 13.6 \\
$=8$ (clipped) & 80.8 & 38.8 \\
\midrule
Mean / Median & 7.18 / 8.00 & 5.79 / 7.20 \\
\bottomrule
\end{tabular*}
}
\end{table}

\textcolor{blue}{
As shown in Tab.~\ref{tab:advantage_scaling}, GRPO+Cap assigns
the maximum scaling factor of 8 to 80.8\% of the rollout groups,
whereas this proportion decreases to 38.8\% with VGS-GRPO.
Meanwhile, VGS-GRPO distributes a larger proportion of groups
across intermediate scaling ranges. These results demonstrate
that the variance gate alleviates the scaling saturation caused
by hard clipping in GRPO+Cap, allowing groups with different
reward variances to receive more differentiated advantage
scaling.
}

\subsection{\textcolor{blue}{Ablation Study on VGS-GRPO Hyperparameters}}
\label{app:vgs_hyperparameter}

\textcolor{blue}{
To further examine the effects of the variance-gate hyperparameters,
we conduct ablation experiments on $\tau$ and $k$, while keeping
$s_{\max}=8$. We include the main configuration for reference.
The results are reported in Tab.~\ref{tab:vgs_hyperparameter}.
}

\begin{table}[t]
\centering
\caption{
\textcolor{blue}{
\textbf{Ablation study on VGS-GRPO hyperparameters.}
The scaling upper bound is fixed at $s_{\max}=8$.
}
}
\label{tab:vgs_hyperparameter}

\vspace{1mm}
\scriptsize
\setlength{\tabcolsep}{3pt}
\renewcommand{\arraystretch}{1.08}

{\color{blue}
\begin{tabular*}{0.98\linewidth}{@{\extracolsep{\fill}}lcccccc@{}}
\toprule
Configuration
& PDMS$\uparrow$
& NC$\uparrow$
& DAC$\uparrow$
& TTC$\uparrow$
& EP$\uparrow$
& C$\uparrow$ \\
\midrule
Main: $\tau=0.06$, $k=40$
& 90.6 & 97.6 & 97.3 & 91.5 & 90.3 & 100.0 \\

$\tau=0.05$, $k=40$
& 91.2 & 98.3 & 98.1 & 93.9 & 88.3 & 99.9 \\

$\tau=0.06$, $k=30$
& 91.2 & 98.4 & 98.1 & 94.0 & 88.3 & 99.9 \\

$\tau=0.07$, $k=40$
& 90.2 & 97.3 & 97.1 & 91.1 & 90.2 & 99.9 \\
\bottomrule
\end{tabular*}
}
\end{table}

\textcolor{blue}{
The results illustrate how the gate parameters regulate the
relative emphasis on fine-grained reward differences.
Increasing $\tau$ expands the range of groups receiving
variance-dependent scaling, whereas increasing $k$ sharpens
the distinction between low- and high-variance groups.
Conversely, decreasing $\tau$ narrows this range, while
decreasing $k$ produces a smoother transition. The observed
changes in EP and safety-related metrics reflect the resulting
shift in optimization preference. These ablations provide
empirical support for the intended roles of $\tau$ and $k$
in controlling variance-dependent scaling.
}

\section{RL Training Subset Construction}
\label{app:rl_subset}

We construct the 12K RL training subset from the full NAVSIM training set
using the SFT model itself. Specifically, we perform deterministic inference
($T=0$) with the SFT model on all 103,083 training samples and evaluate the
predicted trajectories using the official PDMS metrics. Based on these
results, we retain all identified bad cases and perform progress-stratified
sampling over the remaining successful cases. The sampling is conducted with
a fixed random seed of 42. The detailed subset composition is summarized in
Tab.~\ref{tab:rl_subset_sampling}.

We define a sample as a bad case if trajectory parsing fails, or if either
NC$=0$ or DAC$=0$. This results in 2,270 bad cases, all of which are retained
in the RL subset. Among the remaining samples with NC$>0$ and DAC$>0$, we use
the ego-progress (EP) score obtained from the SFT prediction for stratified
sampling. Samples with EP$<0.5$ are excluded, while those with EP$\geq0.5$
are divided into five intervals:
$[0.5,0.6)$, $[0.6,0.7)$, $[0.7,0.8)$, $[0.8,0.9)$, and $[0.9,1.0]$.
We uniformly sample 1,946 examples from each interval, resulting in 9,730
successful samples. Together with the 2,270 retained bad cases, this produces
the final 12,000-sample RL training subset.

\begin{table}[t]
\centering
\caption{\textbf{Details of the 12K RL training subset.}}
\label{tab:rl_subset_sampling}

\begin{tabular*}{0.88\linewidth}{@{\extracolsep{\fill}}lrrr@{}}
\toprule
Category / EP interval & Candidates & Selected & Sampling rate \\
\midrule
Bad cases              & 2,270   & 2,270  & 100.0\% \\
Good, EP$<0.5$         & 1,033   & 0      & 0.0\%   \\
\midrule
Good, $[0.5,0.6)$      & 4,132   & 1,946  & 47.1\%  \\
Good, $[0.6,0.7)$      & 8,958   & 1,946  & 21.7\%  \\
Good, $[0.7,0.8)$      & 15,789  & 1,946  & 12.3\%  \\
Good, $[0.8,0.9)$      & 19,001  & 1,946  & 10.2\%  \\
Good, $[0.9,1.0]$      & 51,900  & 1,946  & 3.7\%   \\
\midrule
Total                   & 103,083 & 12,000 & --      \\
\bottomrule
\end{tabular*}
\end{table}

This sampling strategy preserves all identified hard-failure cases while
preventing the RL subset from being dominated by high-progress trajectories.
Lower-EP successful samples are therefore retained at substantially higher
rates than high-EP samples, yielding greater representation of medium- and
low-progress cases in the final RL subset.

\section{Complementarity Analysis of Driving Experts}
\label{app:expert_complementarity}

We further examine the sample-level complementarity between the progress
expert and the safety expert on both the NAVSIM training and test sets.
For each scenario, we compare the official PDMS of the trajectories generated
by the two experts. A scenario is counted as a win for an expert when its PDMS
is strictly higher; otherwise, it is counted as a tie. The resulting
statistics are summarized in Tab.~\ref{tab:expert_complementarity}.

\begin{table}[t]
\centering
\caption{\textbf{Sample-level complementarity between the progress expert (PE) and safety (SE) expert.}}
\label{tab:expert_complementarity}
\begin{tabular*}{0.96\linewidth}{@{\extracolsep{\fill}}lrrrrrr@{}}
\toprule
& \multicolumn{3}{c}{Sample-level comparison} &
\multicolumn{3}{c}{PDMS} \\
\cmidrule(lr){2-4} \cmidrule(lr){5-7}
Split &
PE wins &
SE wins &
Ties &
SE &
PE &
Oracle \\
\midrule
NAVSIM train &
55.1\% &
5.1\% &
39.8\% &
94.81 &
95.15 &
97.49 \\
NAVSIM test &
57.8\% &
8.6\% &
33.5\% &
91.75 &
90.56 &
94.98 \\
\bottomrule
\end{tabular*}
\end{table}

The progress expert achieves a higher PDMS on the majority of non-tied
scenarios on both splits, while the safety expert remains preferable on a
smaller but non-negligible subset. We therefore use the progress expert as
the student initialization in OPD and introduce the safety expert as the
complementary teacher.

To quantify the remaining complementarity, we further report an oracle that
selects the higher-PDMS trajectory from the two experts for each scenario.
The oracle reaches 97.49 PDMS on NAVSIM train and 94.98 on NAVSIM test,
substantially exceeding either individual expert. This gap indicates that the
two experts retain complementary strengths at the scenario level, motivating
their integration through OPD.

\section{Input and Output Representation}
\label{app:io}

Our main SFT$\rightarrow$RL$\rightarrow$OPD pipeline uses a single current
front-view image (\texttt{CAM\_F0}), together with textual ego-state,
navigation, and trajectory-history information. No multi-view or temporal
image input is used. The input and output configuration is summarized in
Tab.~\ref{tab:io_setting}.

\begin{table}[t]
\centering
\caption{\textbf{Input and output configuration.}}
\label{tab:io_setting}
\begin{tabular}{ll}
\toprule
Item & Setting \\
\midrule
Camera & Current \texttt{CAM\_F0} only \\
History & 4 ego poses at 2\,Hz, $t-1.5$\,s to $t$ \\
Prediction & 8 waypoints at 2\,Hz, $t+0.5$\,s to $t+4.0$\,s \\
Waypoint & $[x,y,\mathrm{yaw}]$ in the current ego frame \\
Coordinates & $x$: forward, $y$: left, yaw in radians \\
Precision & Two decimal places \\
Navigation & left / straight / right / unknown \\
Output & \texttt{<trajectory>...</trajectory>}, without CoT \\
\bottomrule
\end{tabular}
\end{table}

The historical poses and future waypoints are expressed in the current ego
coordinate frame. The prompt additionally provides the current longitudinal
and lateral velocity, longitudinal acceleration, and yaw rate. The model
directly generates the eight future waypoints without explicit
Chain-of-Thought reasoning or intermediate predictions.

\subsection{Prompt Template}
\label{app:prompt}

The following prompt template is used throughout the main
SFT$\rightarrow$RL$\rightarrow$OPD pipeline.

\begin{promptbox}{System}
You are a driving assistant that generates safe and accurate actions.
\end{promptbox}

\begin{promptbox}{User}
The image is the front view at the current time.

\textbf{Command:} \{left / straight / right / unknown\}.

\textbf{Current velocity:}\par
[longitudinal v\_lon=\{v\_lon:.2f\} m/s,
lateral lat\_v=\{lat\_v:.2f\} m/s].

\textbf{Current acceleration:}\par
[longitudinal a\_lon=\{a\_lon:.2f\} m/s$^2$,
yaw rate yaw\_rate=\{yaw\_rate:.2f\} deg/s].

\textbf{Historical trajectory [x,y,yaw]:}\\
\texttt{[}\\
\texttt{[\{x1:.2f\},\{y1:.2f\},\{yaw1:.2f\}],}\\
\texttt{[\{x2:.2f\},\{y2:.2f\},\{yaw2:.2f\}],}\\
\texttt{[\{x3:.2f\},\{y3:.2f\},\{yaw3:.2f\}],}\\
\texttt{[\{x4:.2f\},\{y4:.2f\},\{yaw4:.2f\}]}\\
\texttt{]}

Using the driving scene, ego state, and history, predict the future trajectory.

Output the complete 8-point future trajectory in chronological order
($t+0.5$s, $t+1.0$s, $\ldots$, $t+4.0$s) inside
\texttt{<trajectory></trajectory>}.

Each future point must be [x,y,yaw] in the current ego frame:
$x$ is longitudinal position in meters with positive direction forward;
$y$ is lateral position in meters with positive direction left;
yaw is heading in radians.

If the navigation command conflicts with the actual road structure in the
image, follow the road structure. Keep numerical precision to two decimal
places. Directly predict the future trajectory without chain-of-thought.
Do not produce any text outside the
\texttt{<trajectory></trajectory>} block.
\end{promptbox}

\begin{promptbox}{Assistant}
\texttt{<trajectory>}\\
\texttt{[[x,y,yaw],...,[x,y,yaw]]}\\
\texttt{</trajectory>}
\end{promptbox}

\section{Training Details}
\label{app:training_details}

We use Qwen3-VL-4B for all three training stages: SFT, RL, and OPD. The main
training settings are summarized in Tab.~\ref{tab:training_details}. The vision
encoder, multimodal merger, and language model are jointly optimized with
full-parameter training in all stages. SFT is trained on 16 GPUs for 3 epochs
with a learning rate of $2\times10^{-5}$ and a global batch size of 128. We
use a cosine learning-rate schedule with a warmup ratio of 0.03.

For RL, both the safety and progress experts are initialized from the SFT
checkpoint and trained under the same optimization setting. We use 32 GPUs
for 3 epochs with a learning rate of $1\times10^{-6}$. Each optimization step
samples 128 prompts and generates $K=8$ rollouts per prompt, resulting in
1,024 completions per step. The per-device batch size is 1 and the gradient
accumulation factor is 32. We use a constant learning rate without warmup,
with a KL coefficient of 0.01 and a clipping range of $[0.2,0.3]$.

For OPD, the progress expert is used to initialize the student. The student
is trained for 2 epochs with a learning rate of $2\times10^{-6}$ and a global
batch size of 64. The OPD stage uses 16 GPUs in total. Eight GPUs on one node
are used to train the student, while the other eight GPUs serve the two frozen
teachers, with four GPUs assigned to each teacher to return the teacher
distributions required for distillation. We use one on-policy sample per
prompt and optimize the JSD-based distillation objective with $\beta=0.5$.

\section{Evaluation Metrics}
\label{app:evaluation_metrics}

NAVSIM v2~\citep{navsimv2} extends PDMS to the Extended Predictive Driver
Model Score (EPDMS) by incorporating additional safety, rule-compliance, and
comfort criteria. In addition to no-at-fault collision (NC) and drivable-area
compliance (DAC), EPDMS introduces driving-direction compliance (DDC) and
traffic-light compliance (TLC) as multiplicative terms. Its weighted terms
include time-to-collision (TTC), ego progress (EP), lane keeping (LK), history
comfort (HC), and extended comfort (EC), with weights $5$, $5$, $2$, $2$, and
$2$, respectively. The overall score is computed as
\begin{equation}
\mathrm{EPDMS}
=
\prod_{m\in\{\mathrm{NC},\mathrm{DAC},\mathrm{DDC},\mathrm{TLC}\}}
\tilde{m}
\cdot
\frac{
5\tilde{\mathrm{TTC}}
+5\tilde{\mathrm{EP}}
+2\tilde{\mathrm{LK}}
+2\tilde{\mathrm{HC}}
+2\tilde{\mathrm{EC}}
}{16},
\end{equation}
where each metric is filtered according to the corresponding human trajectory:
\begin{equation}
\tilde{m}
=
\begin{cases}
1, & m(\mathrm{human})=0,\\
m(\mathrm{agent}), & \mathrm{otherwise}.
\end{cases}
\end{equation}
This filtering avoids penalizing the planner for violations that are also
present in the corresponding human trajectory.

\begin{table}[t]
\centering
\caption{\textbf{Training details for SFT, RL, and OPD.}}
\label{tab:training_details}
\begin{tabular*}{0.92\linewidth}{@{\extracolsep{\fill}}lrrrr@{}}
\toprule
Stage & Epochs & Learning rate & Global batch & GPUs \\
\midrule
SFT & 3 & $2\times10^{-5}$ & 128 & 16 \\
RL  & 3 & $1\times10^{-6}$ & 128 prompts $\times$ 8 & 32 \\
OPD & 2 & $2\times10^{-6}$ & 64 & 16 \\
\bottomrule
\end{tabular*}
\end{table}

\section{Additional Qualitative Results}
\label{app:qualitative_results}

\begin{figure}[t]
    \centering
    \includegraphics[width=\linewidth]{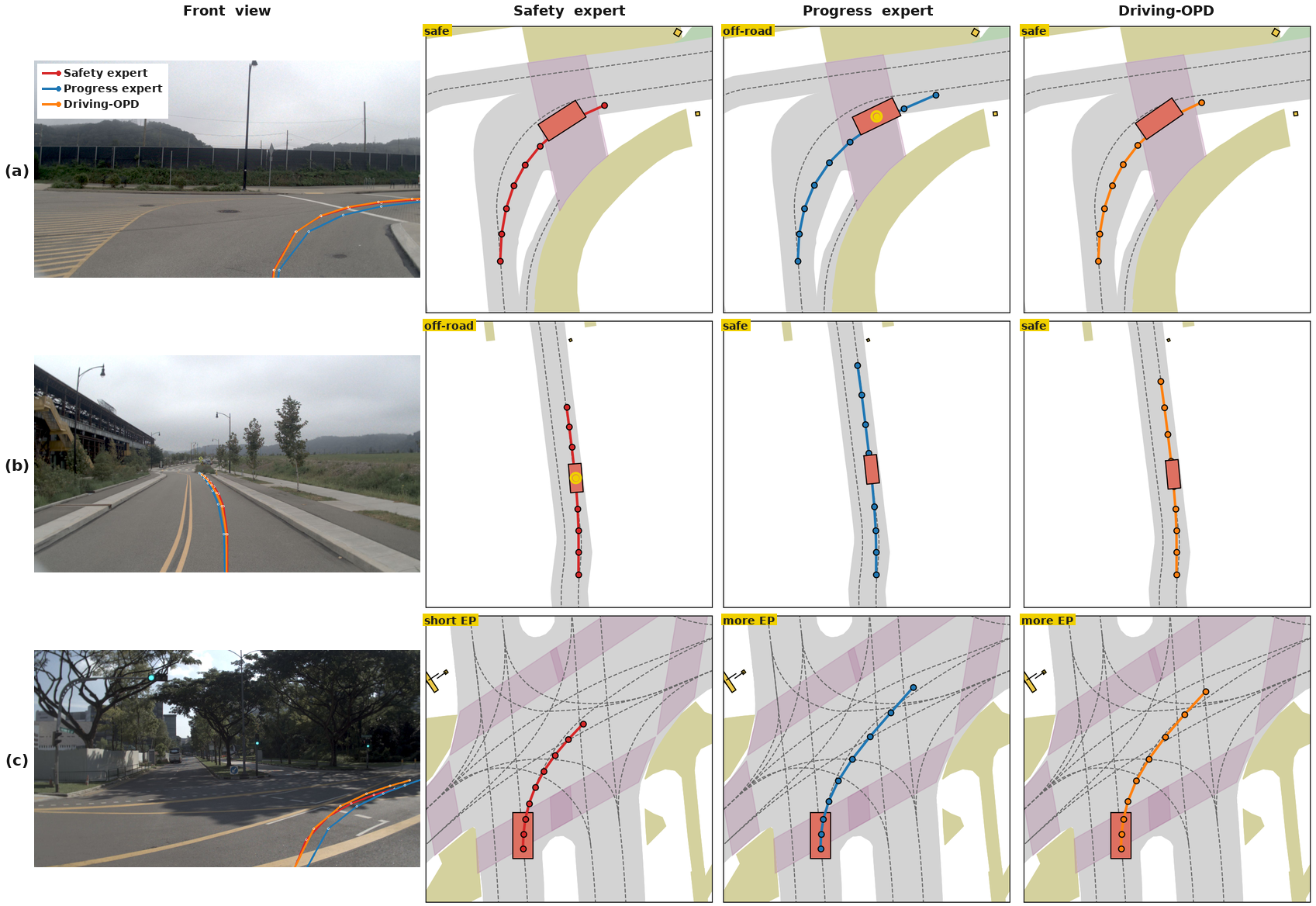}
    \caption{\textbf{Successful cases of Driving-OPD(1).}}
    \label{fig:qualitative_success_1}
\end{figure}

\begin{figure}[t]
    \centering
    \includegraphics[width=\linewidth]{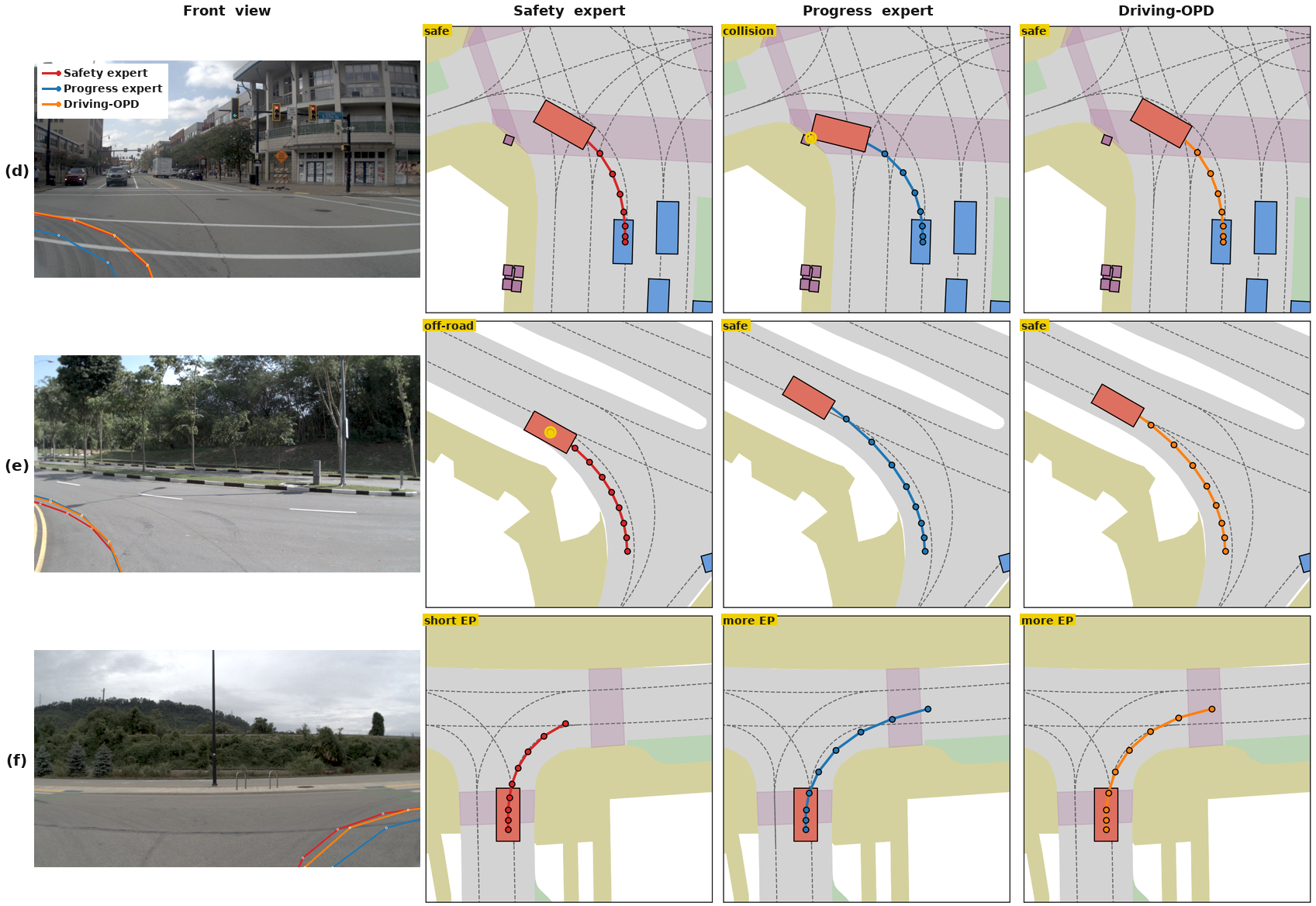}
    \caption{\textbf{Successful cases of Driving-OPD(2).}}
    \label{fig:qualitative_success_2}
\end{figure}

\begin{figure}[t]
    \centering
    \includegraphics[width=\linewidth]{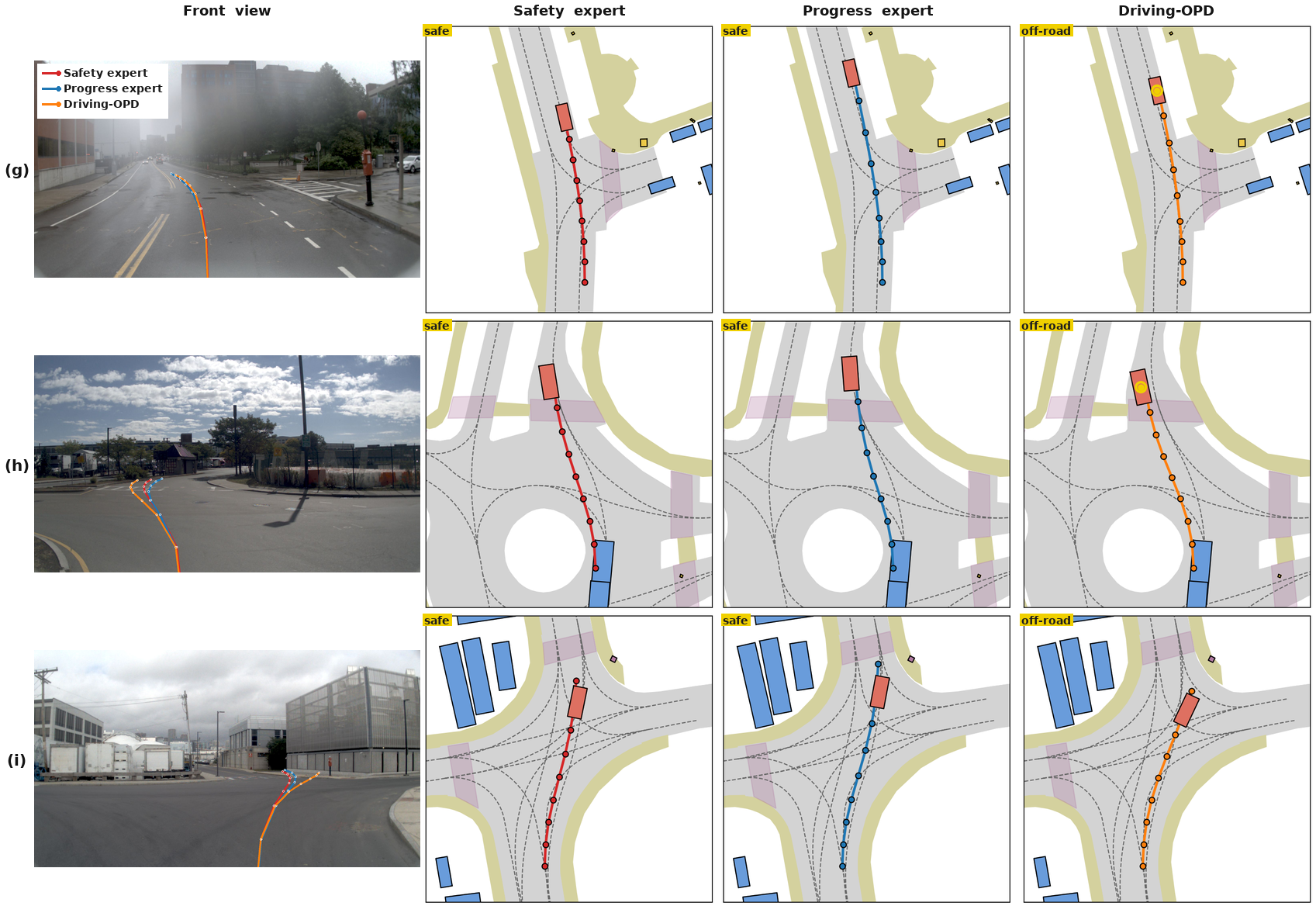}
    \caption{\textbf{Failure cases of Driving-OPD.}}
    \label{fig:qualitative_failure}
\end{figure}

We provide additional qualitative results of Driving-OPD.
Figs.~\ref{fig:qualitative_success_1} and
\ref{fig:qualitative_success_2} show successful cases, while
Fig.~\ref{fig:qualitative_failure} shows failure cases.

\end{document}

%% file: math_commands.tex
\usepackage{amsmath,amsfonts,bm}

\def\eqref#1{equation~\ref{#1}}

\def\1{\bm{1}}

\DeclareMathAlphabet{\mathsfit}{\encodingdefault}{\sfdefault}{m}{sl}
\SetMathAlphabet{\mathsfit}{bold}{\encodingdefault}{\sfdefault}{bx}{n}

